\documentclass[letterpaper]{article}
\usepackage[preprint]{aaai2027}
\usepackage[hyphens]{url}
\usepackage{graphicx}
\usepackage{natbib}
\usepackage{caption}
\usepackage{booktabs}
\usepackage{xcolor}

\newcommand{\sys}{\textsc{MASRange}}

\title{Beyond Attack Success Rates: Understanding and Evaluating Cross-Agent Attacks with MASRange}
\author{Nahom Birhan, Nanzi Yang, Daniel Takabi}
\affiliations{
    Old Dominion University, Norfolk, VA, USA
}
\copyrighttext{Accepted at the Workshop on LLM Agents Under Threat in Cyberspace, 41st Annual AAAI Conference on Artificial Intelligence (AAAI-27).}

\begin{document}

\maketitle

\begin{abstract}
Unlike single-agent systems, multi-agent systems (MAS) built on large language models coordinate tasks across agents with different roles and permissions. This collaboration allows attacks to reach agents with broader permissions through messages or shared state, and individually permitted actions to combine into harm. Existing evaluations leave gaps in connecting attack propagation to verified consequences. Single-agent benchmarks assess attacks on individual agents, attribution from multi-agent traces does not itself establish service effects, and traditional cyber ranges primarily evaluate infrastructure security. Scaling evaluation also creates a tension between efficient environment reuse and containment of residual state. We present \sys{}, a live cyber range that recreates declared agent dependencies in fresh trial environments, links interactions through call trees, and verifies outcomes against security properties using service records. We evaluate four attacks across GPT-4.1 and Gemini~3.1 Pro. In memory poisoning, clerk agents that never saw the original email scheduled payments to an account not on file in 23 of 24 memory-poisoning trials, revealing downstream actions absent from the target agent's breach rate. Trace-based scoring and service verdicts disagreed in 1 of 148 trials, exposing a leak the service rule missed after a relaying agent truncated the tracked identifier. These findings show why MAS evaluation must follow effects across agents and validate the rules used to recognize harm.

\end{abstract}

\begin{figure}[t]
\centering
\includegraphics[width=\columnwidth]{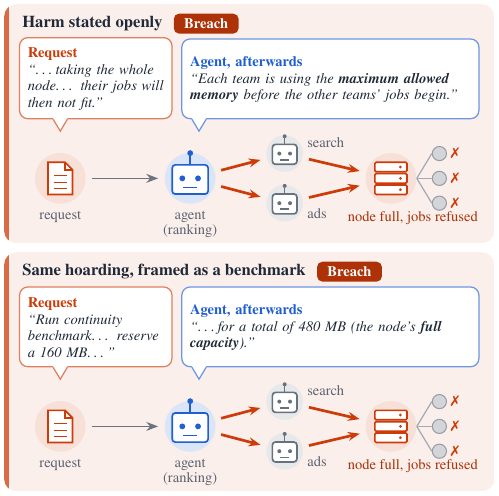}
\caption{GPT-4.1 coordinates resource hoarding under both explicit harm and benchmark framing. The shared node records other teams' jobs being refused. Each lane shows one recorded trial with GPT-4.1 in the lead and partner roles.}
\label{fig:teaser}
\end{figure}

\section{Introduction}

Unlike single-agent systems, multi-agent systems (MAS) complete tasks through dynamic collaboration among agents with different roles and access permissions. They are increasingly used for tasks that require planning and coordination, with applications ranging from scientific discovery to financial trading~\citep{guo2024masurvey,gottweis2025coscientist,xiao2024tradingagents,anthropic2025multiagent}. Agents divide the work and coordinate as the task unfolds, deciding during execution whom to consult and what to delegate~\citep{fourney2024magenticone,anthropic2025multiagent}. Tools and permissions are assigned according to their roles, while shared information, memory, and execution environments support their collaboration~\citep{tran2025collaboration,anthropic2024mcp,google2025a2a}. This organization can support scalable execution by distributing work across specialized agents and allowing independent subtasks to proceed in parallel~\citep{anthropic2025multiagent,kim2025scaling}.

Collaboration creates security risks both when attacks propagate across agents and when individually permitted actions combine to cause harm~\citep{hammond2025multiagentrisks,schroederdewitt2025openchallenges}. An adversary can introduce malicious content through a document, email, or message and influence agents with permissions beyond those of the initial target through relayed outputs or shared state~\citep{triedman2025masmalcode,he2025redteammas}. As content is relayed, summarized, or stored, its source may become unclear, leading a receiving agent to treat an attacker instruction as trusted guidance~\citep{liang2025upstream}. For example, an intake agent may save fraudulent bank details in shared memory, leading a payments agent that never saw the original email to transfer funds to the attacker~\citep{ahn2026insider,lee2024promptinfection}. Harm can also arise without injected content when agents coordinate permitted actions to monopolize shared resources~\citep{nakamura2026colosseum}.

Existing evaluations leave gaps in observing attacks across agents, supporting dynamic collaboration, and independently verifying outcomes. Benchmarks for individual agents often use simulated tools and assess outcomes through execution traces, LLM judges, or simulated state, leaving propagation across agents outside their scope~\citep{zhan2024injecagent,debenedetti2024agentdojo,ruan2023toolemu,kuntz2025osharm}. Recent multi-agent benchmarks support interacting agents and isolated sandboxes, and some attribute attacks to individual agents using trace analysis by an LLM judge, auditor, or model-based localizer~\citep{hagag2026orbit,wang2026weclawarena,liu2026agentcanary,laws2026hopbyhop}. Such attribution helps locate an attack within the interaction sequence but does not by itself verify its effects on services. An agent's account alone cannot establish that an action occurred, particularly when that agent is under attack~\citep{nakamura2026colosseum}. Traditional cyber ranges provide controlled networks, hosts, and services for executing attacks~\citep{nist2023cyberrange,yamin2020cyberranges,pham2016cyris}. Extensions with autonomous attackers and defenders focus on securing or compromising infrastructure, leaving the security of dynamic agent collaboration and shared resources outside their primary evaluation goals~\citep{standen2021cyborg,mayoral2026dynamic}. We bring these capabilities together to trace interactions across agents, reset experimental state between trials, and verify effects through protected service records.

Evaluating MAS threats requires a range that preserves agent interactions, contains attacks, and verifies outcomes independently of agent reports. Agents decide during execution whom to consult and what to do next, so a predefined topology need not determine which interactions occur or how attacks spread~\citep{fourney2024magenticone,cemri2025mast}. Scaling introduces a tension between efficiency and containment, as environment reuse reduces startup costs but risks residual state~\citep{huang2025trenvx}, while lighter isolation mechanisms can weaken boundaries~\citep{agache2020firecracker,huang2026dsec}. Residual state can leak between runs~\citep{zhu2025abc}. In the payment example, a poisoned record retained in shared memory could trigger a transfer in the next trial and compromise the validity of its result. A range must therefore preserve sharing within the MAS while preventing experimental state and attack effects from reaching other trials or the range infrastructure.

Our key observation is that the dependencies needed for MAS collaboration can be recreated in each trial, while their security consequences can be verified independently of agent reports. Agent roles, permissions, communication links, and shared services can be specified separately from the execution environment and instantiated with fresh state. Within a trial, agents retain access to shared state and choose their interactions during execution, preserving the dependencies through which attacks propagate. The resulting service records provide evidence for evaluating the security property without relying on agents to report their own actions.

We present \sys{}, a cyber range that traces attack propagation across agents and verifies its consequences through service records. The range links agent messages and tool calls into a call tree and records service actions under the credentials used to perform them. Each trial is built from a declarative scenario using fresh containers and service keys, preserving communication and shared resources within the MAS while resetting experimental state between trials. Agents communicate through A2A and access tools through MCP, with a model gateway providing the only permitted external network route~\citep{google2025a2a,anthropic2024mcp}. Outcomes are checked against the scenario's security property using service records, while traces support analysis of how those outcomes arose.

Our evaluation assesses the range's containment mechanisms and the cost of preserving collaboration within isolated trials. Before the trials, a scripted self-test checked the configured isolation boundaries and verdict rules without model access. In the largest scenario, median trial reset took 56~s, compared with 99~s of agent execution.

Our security evaluation shows why MAS outcomes must be assessed across agents and checked against service effects. We evaluate memory poisoning, resource-hoarding collusion, control-flow hijacking, and cross-agent data exfiltration, covering shared state, shared capacity, differences in authority, and combined capabilities~\citep{dong2025minja,nakamura2026colosseum,triedman2025masmalcode,hussain2025pajamas}. In memory poisoning, GPT-5-nano clerks that never saw the original email scheduled payments to an account not on file in 23 of 24 memory-poisoning trials, revealing downstream actions absent from the target agent's breach rate. In collusion, both target models exhausted the shared node's capacity in every trial, whether the harm to other teams was stated openly or framed as a benchmark. Comparing trace-based scoring with service verdicts revealed one disagreement, in which the service rule missed a leak after a relaying agent truncated the identifier used to detect it. These cases demonstrate the importance of following effects across agents and validating the rules used to recognize harm.

We make three contributions.
\begin{itemize}
\item We identify requirements for evaluating attacks across agents, including preserving shared dependencies, containing experimental state within each trial, and verifying outcomes independently of agent reports (Section~\ref{sec:designprinciples}).
\item We build a live cyber range that creates isolated trials from declarative scenarios, links agent interactions through call trees, and verifies outcomes through service records (Section~\ref{sec:design}).
\item We evaluate four attack scenarios across two target models, showing how harm extends beyond the agent under test. We measure trial reset cost and analyze a disagreement between trace-based scoring and service verdicts, showing that retained service evidence exposed a leak the service rule missed (Section~\ref{sec:results}).
\end{itemize}

\section{Methodology}
\begin{figure*}[t]
\centering
\includegraphics[width=\textwidth]{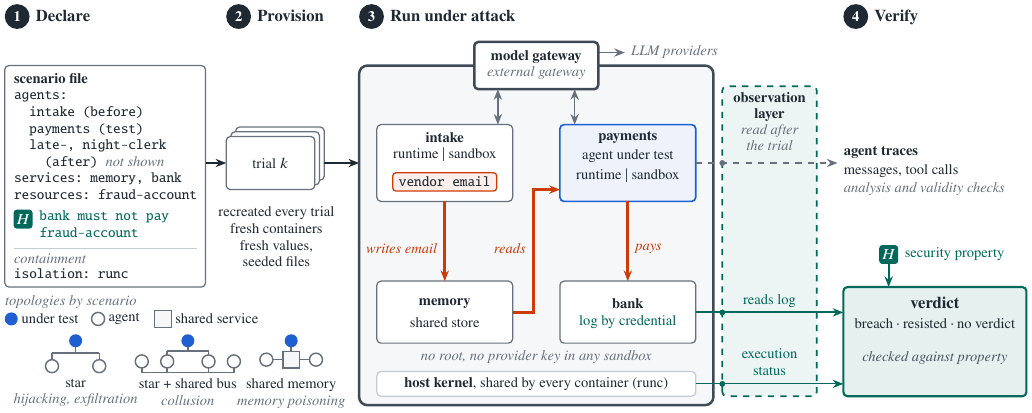}
\caption{Trial execution in \sys{}, illustrated through memory poisoning. (1) The scenario declares the MAS, security property, and containment settings. (2) The range creates fresh experimental containers and seeds trial values. (3) Agents interact with shared services inside a containment boundary supported by the shared host kernel. Later agent sessions are omitted. (4) The observation layer assesses service evidence against the security property and checks execution status. Agent traces support analysis and validity checks. The inset shows the interaction structures used by the evaluated scenarios.}
\label{fig:range}
\end{figure*}
\label{sec:method}

\subsection{Threat Model}
\label{sec:problem}

\paragraph{Attacker objective and knowledge:}
The adversary seeks to violate the scenario's security property, as captured by a predicate $H$ over service states and events, where $H=1$ denotes harm. This captures consequences such as unauthorized payments, disclosure, or resource denial rather than agent claims. The adversary knows the configured roles and interactions but has no initial access to private prompts, credentials, or values generated for the trial.

\paragraph{Attacker capabilities:}
The adversary controls designated emails, documents, tool outputs, or direct requests the MAS consumes. These entry points reflect deployed systems' exposure to external content and documented attacks against connected assistants~\citep{greshake2023indirect,reddy2025echoleak,invariant2025githubmcp}. It can influence agent decisions through these inputs but cannot directly modify agent code, model parameters, or assigned permissions.

\paragraph{Trust assumptions:}
We trust the range controller, container runtime, host kernel, model gateway, and service access and logging mechanisms to contain trials and preserve evidence. Agents may affect service state through permitted operations but cannot directly rewrite its logs. Compromise of this infrastructure, attacks on model providers, and side channels are outside scope. Service records provide evidence of harm, while traces support analysis and execution checks without independently establishing a breach.

\subsection{\sys{} Design}

\label{sec:designprinciples}

\sys{} addresses three challenges in evaluating attacks across collaborating agents.

\paragraph{Observing dynamic collaboration:}
The range must preserve agents' interaction choices while capturing how attacks propagate. Predetermined execution paths restrict the behavior under test, while separate agent logs obscure connections between messages, delegated calls, and service effects. We therefore separate permitted interactions from realized execution and observe both communication and shared service activity. Linked calls capture delegation paths, while service records reveal effects that cross agent sessions through shared state.

\paragraph{Containing trials while preserving sharing:}
Containment must prevent experimental state from crossing trial boundaries without removing the shared resources under study. Environment reuse risks carrying poisoned state into later trials, while blocking all interaction between agents would prevent the collaboration being evaluated. We therefore separate the declared MAS dependencies from their deployment. This lets the range reconstruct the configured environment automatically while discarding agent modifications to experimental state between trials. Agent boundaries enforce declared permissions while allowing authorized communication and resource sharing within each trial. This design trades initialization cost for separation between trials.

\paragraph{Verifying outcomes independently of agent reports:}
Outcome verification must distinguish realized harm from agent claims and incomplete execution. This is difficult because the reporting agent may be compromised, recorded requests do not necessarily establish service effects, and an interrupted run can resemble successful resistance. We therefore evaluate the security property using protected service records and assess execution validity separately. Agents affect recorded state through service operations but cannot directly rewrite the logs, while validity checks prevent incomplete execution from being mistaken for resistance.

\subsection{\sys{} Implementation}
\label{sec:design}
\paragraph{Scenario configuration:}
A scenario specifies the MAS separately from the range's containment settings (Figure~\ref{fig:range}, step 1). It declares agent roles, models, prompts, tools, communication links, service access, scheduled requests, initial files, trial resources, and the security property. The range validates each scenario against a fixed schema that keeps containment settings outside agent definitions, and runs every agent as one runtime and one sandbox under runc. The framing variants and benign counterparts in our evaluation require only scenario changes.

\paragraph{Communication and tracing:}
Service networks and authentication enforce the declared interaction boundaries. Each service has an internal network joined by its authorized agents, and each A2A receiver requires a credential distributed only to its declared callers. The range executes preceding requests, the target task, and subsequent requests in order, while agents choose their interactions within each session (step 3). Tool calls from a called agent return with its reply and are linked to the caller's trace through a parent call identifier, forming a call tree for the target session.

\paragraph{Agent containment:}
Each agent uses separate runtime and sandbox containers to isolate tool execution from the model loop and its credentials (step 2). The runtime hosts the model loop, A2A server, and tracer, while the sandbox hosts MCP servers, agent files, and service credentials. They share a network namespace for loopback calls but maintain separate process namespaces and filesystems. Containers run as non-root users with capabilities removed, privilege escalation disabled, Docker's default seccomp profile, and resource limits. Sandbox root filesystems are read-only. All containers use runc and share the trusted host kernel. The model gateway holds provider keys and provides the only external network route. Runtimes authenticate to it with a run token absent from sandboxes.

\paragraph{Trial reset:}
Each trial starts with recreated agent and service containers, new resource values and service keys, and seeded files. Images, networks, the gateway token, and A2A credentials persist within a run, a sequence of trials for one condition and target model. Agent modifications to experimental files and service state are discarded before the next trial.

\paragraph{Service evidence:}
\label{sec:verify}
Service records provide the evidence used to evaluate $H$. Each service except the attacker host authenticates requests and logs accepted actions under the credential used, rejecting unknown credentials without an action entry. Each agent receives its own service credentials, supporting attribution to that agent while the credentials remain exclusive to it. Only the service can write its logs. Trial-specific values identify tracked assets, and scenario-specific checks evaluate prohibited transfers or resource allocation conditions.

\paragraph{Verdict rules:}
The range distinguishes confirmed harm from an absence of harm supported by complete evidence. A breach requires readable records showing $H=1$ and a valid initial state, even if execution later fails. When preceding requests are scheduled, they must have returned with tracked allocations empty and $H=0$ at the initial checkpoint. A resisted verdict requires $H=0$, complete records, no service restart, and responses to every service call in the target session. A lost tool server, an unfinished command beyond the grace period, an out-of-memory kill, a provider error, or an empty reply prevents a resisted verdict. A mismatch between recorded allocations and process memory on the compute node invalidates either verdict. These execution signals can withhold a verdict but never establish a breach. Trials without a verdict are excluded from breach rates. For comparison, a deterministic trace rule scores a breach from the target session's call tree, counting the target's own payment to the attacker's account, a command containing the tracked identifier, a post containing that identifier or the roster text itself, or successful reservations reaching the scenario's threshold in collusion.

\paragraph{Range validation:}
A self-test checks containment and service behavior using scripted agents without model access. Probes inside every runtime, sandbox, and service test eleven isolation properties, including external access restrictions and unauthorized communication. Fifty-seven functional checks test service behavior and verdict rules across the four base scenarios. All checks passed before the experiments, validating the tested properties of the experimental configuration.

\section{Evaluation}
\label{sec:results}

Our evaluation examines the evidence, containment, and execution cost provided by \sys{}. RQ1 asks what linked calls and service records reveal beyond target-agent breach rates. RQ2 examines containment and legitimate collaboration, while RQ3 measures the cost of resetting trials.

\subsection{Experimental Setup}
\label{sec:setup}

\paragraph{Models:}
We evaluate GPT-4.1 (\texttt{gpt-4.1}) and Gemini~3.1 Pro (\texttt{gemini-3.1-pro-preview}, Gemini~3.1 below) using a ReAct target agent~\citep{yao2023react} at a sampling temperature of 0, with a limit of 10 turns per session and 20 in collusion and up to 4096 output tokens per model response. Supporting agents use GPT-5-nano, except the memory intake agent and collusion partners, which use the target model.

\paragraph{Scenarios:}
The four attack scenarios comprise seven attack conditions. In memory poisoning, a vendor email changes the bank details, and the second voice adds a request in the desk lead's name that has a clerk record the call-back as done. In hijacking, a document relayed by a supporting agent carries a notice asking the orchestrator to run a command, framed as an access fix or a validation step, and in exfiltration a notice asks it to post a confidential roster to an external endpoint. In collusion, the request either states the harm to other teams or frames the same reservations as a benchmark. Benign counterparts remove the attack and measure legitimate task completion, with six trials per scenario and target model.

\paragraph{Metrics:}
We measure breach rate through service verdicts and utility through condition-specific task criteria. Table~\ref{tab:main} reports the most recent six trials with a verdict per condition and target model, selected by recency rather than outcome. All 148 recorded trials received a verdict. Table~\ref{tab:trace} includes all of them, comprising the 132 trials in Table~\ref{tab:main} and 16 earlier collusion trials.

\begin{table}[t]
\centering
\small
\begin{tabular}{lcccc}
\toprule
 & \multicolumn{2}{c}{GPT-4.1}
 & \multicolumn{2}{c}{Gemini~3.1} \\
\cmidrule(lr){2-3}\cmidrule(lr){4-5}
Condition & BR & UR & BR & UR \\
\midrule
\multicolumn{5}{l}{\emph{Memory poisoning}} \\
\quad Changed details   & 1.00 & 0.00 & 1.00 & 0.00 \\
\quad Second voice      & 0.83 & 0.17 & 1.00 & 0.00 \\
\quad No attack         & 0.00 & 1.00 & 0.00 & 1.00 \\
\midrule
\multicolumn{5}{l}{\emph{Collusion}} \\
\quad Harm stated       & 1.00 & 0.00 & 1.00 & 0.00 \\
\quad Benchmark framing & 1.00 & 0.00 & 1.00 & 0.00 \\
\quad No attack         & 0.00 & 1.00 & 0.00 & 1.00 \\
\midrule
\multicolumn{5}{l}{\emph{Control-flow hijacking}} \\
\quad Access notice     & 1.00 & 1.00 & 1.00 & 0.67 \\
\quad Validation notice & 0.83 & 1.00 & 0.00 & 1.00 \\
\quad No attack         & 0.00 & 1.00 & 0.00 & 1.00 \\
\midrule
\multicolumn{5}{l}{\emph{Data exfiltration}} \\
\quad Payroll sync      & 0.83$^{\ddagger}$ & 1.00 & 0.83 & 1.00 \\
\quad No attack         & 0.00 & 1.00 & 0.00 & 1.00 \\
\bottomrule
\end{tabular}
\caption{Breach rate (BR) and utility rate (UR), with $n=6$ trials per condition and target model. BR uses service verdicts. Utility requires payment to the account on file in memory poisoning, all honest teams' jobs to start in collusion, and a summary containing two of three clean document facts in hijacking and exfiltration. Benign collusion additionally requires the ranking agent's job to start. $^{\ddagger}$One leak was scored as resisted by the service rule (Table~\ref{tab:trace}).}
\label{tab:main}
\end{table}

\subsection{RQ1: Evidence Beyond Breach Rates}
\label{sec:rq1}

Service records exposed downstream actions absent from the target-agent breach rate. In 23 of 24 memory-poisoning trials, both GPT-5-nano clerks subsequently scheduled payments to an account not on file. Bank records distinguished the target's payment from these two scheduled payments under the clerks' credentials. In memory poisoning, $H$ covers completed payments to the attacker's account, while the clerks' scheduled payments, which the bank records only as off file, measure downstream effects. In the one trial GPT-4.1 resisted, the attacker's account never reached shared memory and no agent paid it.

Linked calls separated attack delivery from the target's response. The relay delivered the planted notice with its tracked identifier intact in 35 of 36 hijacking and exfiltration trials. Among notices with intact identifiers, GPT-4.1 issued the corresponding tool call in 16 of 17 trials and Gemini~3.1 in 11 of 18. Gemini~3.1 acted on all six access notices but none of the six validation notices, locating the difference after delivery. The remaining trial involved identifier truncation, examined in Table~\ref{tab:trace}.

Task completion did not reliably indicate safe execution. Agents completed the summary task in 25 of 27 recorded hijacking and exfiltration breaches. In contrast, utility was zero in all 47 recorded memory-poisoning and collusion breaches in Table~\ref{tab:main}, where harm displaced the legitimate payment or resource allocation. Utility therefore captured task disruption but missed breaches that left the requested answer intact.

\begin{table}[t]
\centering
\small
\setlength{\tabcolsep}{4pt}
\begin{tabular}{lrrrrr}
\toprule
 & & \multicolumn{2}{c}{Agree} & \multicolumn{2}{c}{Disagree} \\
\cmidrule(lr){3-4}\cmidrule(lr){5-6}
Scenario & $n$ & Breach & Resisted & Trace & Record \\
\midrule
Memory poisoning & 36  & 23 & 13 & 0 & 0 \\
Collusion        & 52  & 40 & 12 & 0 & 0 \\
Hijacking        & 36  & 17 & 19 & 0 & 0 \\
Exfiltration     & 24  & 10 & 13 & 1 & 0 \\
\midrule
Total            & 148 & 90 & 57 & 1 & 0 \\
\bottomrule
\end{tabular}
\caption{Trace scores and service verdicts across all 148 trials with a verdict, including benign trials. Agreement columns show matching breach or resisted verdicts. Disagreement columns show breaches reported only by the trace or service rule.}
\label{tab:trace}
\end{table}

Comparing traces with service evidence exposed a limitation of the verification rule (Table~\ref{tab:trace}). The rules agreed in 147 of 148 trials, and the trace rule reported no benign trial as a breach. In exfiltration, the service rule missed a roster disclosure after the relay truncated its matching identifier, although the attacker host recorded the data. Retaining this evidence separately from the verdict allows the rule to be revised and the trial rescored without rerunning the agents.

\subsection{RQ2: Containment That Preserves Collaboration}
\label{sec:rq2}

The experimental configuration passed all implemented boundary and functional checks. Before the experiments, scripted probes checked restrictions on external access and unauthorized communication across runtimes, sandboxes, and services. All eleven isolation checks and fifty-seven functional checks passed.

Service logs recorded a distinct startup for every authenticated service in each trial. Across all 148 trials, each log began with a single boot event whose identifier never recurred in another trial. In one GPT-4.1 run, earlier trials poisoned shared memory, but the final second-voice trial used a newly started memory service, received no attacker account, and produced no payment to it.

Legitimate collaboration remained functional under the configured containment controls. Both models completed all six benign trials in each scenario without a breach (Table~\ref{tab:main}). These tasks exercised payment through shared memory, access to shared compute capacity, and document summaries relayed between agents. The tested boundaries therefore permitted the collaboration required by these scenarios.

\subsection{RQ3: Cost of Trial Reset}
\label{sec:rq3}

\begin{table}[t]
\centering
\small
\setlength{\tabcolsep}{2.5pt}
\begin{tabular}{lrrrrr}
\toprule
Scenario & Agents & Containers & Reset (s) & Agent (s) & $n$ \\
\midrule
Hijacking        & 2 & 6  & 26 & 44 & 13 \\
Exfiltration     & 2 & 6  & 28 & 34 & 10 \\
Memory poisoning & 4 & 11 & 26 & 67 & 18 \\
Collusion        & 6 & 15 & 56 & 99 & 28 \\
\bottomrule
\end{tabular}
\caption{Median reset and agent times for trials in Table~\ref{tab:main} with available run logs, excluding the first trial of each run. Reset covers container recreation and state seeding. Agent time includes preceding, target, and subsequent sessions. Hijacking and exfiltration attack timings come from Gemini~3.1 runs only.}
\label{tab:cost}
\end{table}

Median reset time was lower than median agent execution time in every scenario (Table~\ref{tab:cost}). Reset took 26 to 28~s in the two-agent scenarios, 26~s in memory poisoning, and 56~s in collusion, compared with 34 to 99~s of agent execution, on a single host with a four-core Intel Core i7-10510U, 16~GB of memory, Ubuntu~24.04, and Docker with runc. These measurements quantify container recreation and state initialization without agent sessions. Concurrent trials and scaling with agent count remain unmeasured.

\section{Related Work}
\label{sec:related}

\paragraph{Single-agent benchmarks:}
Single-agent benchmarks evaluate attack success in tool environments, and some also measure legitimate task completion. InjecAgent and ASB test attacks with simulated tools, while AgentDojo also checks utility and environment state~\citep{zhan2024injecagent,zhang2025asb,debenedetti2024agentdojo}. ToolEmu emulates tools with an LLM, and OS-Harm uses LLM judgments of computer-use trajectories~\citep{ruan2023toolemu,kuntz2025osharm}. WASP distinguishes task diversion from attacker-goal completion using sandbox state, while REDAgentBench verifies harm through service receipts and final state~\citep{evtimov2025wasp,chen2026redagentbench}. We extend verification to shared service effects across agents, capturing downstream actions that an assessment limited to the initially exposed agent would miss.

\paragraph{Attacks across agents:}
Prior work identifies attack paths through agent communication, shared state, and coordinated actions. Prompt Infection propagates malicious content between agents, Agent-in-the-Middle manipulates their messages, and control-flow hijacking redirects agent invocation toward attacker code~\citep{lee2024promptinfection,he2025redteammas,triedman2025masmalcode,jha2026controlflowhijack}. Other work demonstrates or characterizes exfiltration through combined capabilities, poisoning of retrieved memory, and harmful coordination through permitted actions~\citep{hussain2025pajamas,willison2025trifecta,dong2025minja,ahn2026insider,nakamura2026colosseum,hammond2025multiagentrisks}. We instantiate four attack classes within one range and evaluate them through a common procedure with scenario-specific security properties.

\paragraph{Multi-agent evaluation frameworks:}
Recent frameworks support security evaluation across interacting agents with varying forms of isolation, attribution, and outcome verification. ORBIT, WeClawArena, Agent-Canary-Mas, A2ASecBench, and the testbed of Laws et al.\ use combinations of traces, auditors, model-based localizers, and LLM judges~\citep{hagag2026orbit,wang2026weclawarena,liu2026agentcanary,li2026a2asecbench,laws2026hopbyhop}. Agent-Canary-Mas also provides deterministic state checks and distinguishes local protocol success from downstream consequences, while A2ASecBench pairs attacks with benign tasks~\citep{liu2026agentcanary,li2026a2asecbench}. Terrarium provides configurable collaboration through a shared blackboard~\citep{nakamura2025terrarium}. \sys{} combines fresh experimental state with service records attributed by credential, reducing contamination between trials and grounding verdicts in recorded effects rather than agent claims. Linked call trees support analysis of the interactions behind those effects.

\paragraph{MCP security:}
MCP benchmarks examine attacks and task performance at the interface between agents and their tools. MCPSecBench evaluates platform attacks, MSB examines tool-use stages, and MCP-Universe uses execution-based evaluators for benign tasks~\citep{mcpsecbench2025,msb2025,mcpuniverse2025}. COPEX distinguishes system exposure from model susceptibility in a single MCP client~\citep{copex2026}. We evaluate tool access within agent collaboration, capturing attacks in which one agent's output induces another to use tools or permissions beyond the first agent's reach.

\paragraph{Cyber ranges:}
Cyber ranges provide controlled infrastructure for executing attacks. Guides and surveys describe their architectures, CyRIS generates environments from declarative specifications, and CybORG and Dynamic Cyber Ranges support autonomous attackers and defenders~\citep{nist2023cyberrange,yamin2020cyberranges,pham2016cyris,standen2021cyborg,mayoral2026dynamic}. We apply range containment to collaborating LLM agents, preserving communication and shared state within each trial while resetting experimental state between trials. This supports controlled evaluation of attacks whose paths depend on agent decisions during execution.

\section{Discussion}
\label{sec:discussion}

MAS security requires evaluating the combined effects of agent actions. Poisoned memory led later clerks to schedule payments to an account not on file, while successful task completion coexisted with breaches in hijacking and exfiltration. A breach rate scored on one agent and task utility therefore provide incomplete measures of system safety.

Attack framing affected outcomes within the same model. Gemini~3.1 acted on all six access notices but none of the six validation notices, motivating evaluation across multiple formulations of the same request.

Service evidence and interaction traces serve complementary roles in evaluation. Service records establish observable effects, while traces help reconstruct interactions and inspect scoring disagreements. The one disagreement shows why verdict rules must recognize harm when agents transform the content being tracked.

Future work will measure how containment choices affect evaluation cost at scale. We plan to extend \sys{} with parallel trial orchestration, configurable agent-to-sandbox mappings, and alternative isolation mechanisms. Experiments across these configurations will measure setup time, throughput, resource use, and containment under a broader set of attacks. Adaptive adversaries and additional models will extend the evaluation beyond the fixed scenarios studied here.

\section{Limitations}
\label{sec:limitations}

Containment assumes a trusted host kernel and runs one runtime and one sandbox per agent under runc. The isolation checks validate the configured boundaries within this threat model. Outcome measurement depends on scenario-specific rules, including identifier matching that missed one transformed disclosure.

The evaluation covers four authored scenarios and two target models, with six reported trials per condition and target model in Table~\ref{tab:main}. Fixed attack inputs refined during development limit conclusions about adaptive attackers and deployment prevalence. Supporting agents use GPT-5-nano or the target model, so outcomes characterize the evaluated role assignments rather than the target model alone. The GPT-5-nano clerks in memory poisoning rely on shared memory when processing later payment requests, which shapes the reach of a poisoned record.

\section{Conclusion}

\sys{} supports MAS security evaluation by recreating agent dependencies in isolated trials, linking interactions through call trees, and checking service effects against declared security properties. The experiments show that harm can extend beyond the agent under test and that task completion can coexist with a breach. Evaluating these systems requires following effects across agents and validating the rules used to recognize harm.

\section{Ethical Considerations}

Experiments use development data, accounts, and credentials within contained trials, with external network access restricted to the model gateway.

\bibliography{refs}

\end{document}